\documentclass[runningheads]{llncs}
\usepackage[T1]{fontenc}
\usepackage{graphicx}

\usepackage[disable]{todonotes}

\usepackage{xspace}

\usepackage{amsmath}
\usepackage{bm}
\usepackage{enumitem}

\usepackage{algorithm}
\usepackage{algpseudocode}

\usepackage{booktabs}
\usepackage{multirow}

\usepackage{tikz}
\usepackage{pgfplots}
\usepackage{pifont}
\usepackage{balance}
\usepackage{fancyvrb}
\usepackage[hidelinks]{hyperref}
\usepackage{url}
\usepackage{bbding} %
\usepackage{fontawesome} %

\pgfplotsset{compat=1.18}
\usepgfplotslibrary{groupplots}
\usetikzlibrary{arrows.meta,positioning,shapes.geometric,fit,backgrounds,calc}

\definecolor{anchorblue}{RGB}{31,86,140}
\definecolor{anchorgreen}{RGB}{34,120,80}
\definecolor{anchoramber}{RGB}{198,124,20}
\definecolor{anchorgrey}{RGB}{110,110,110}
\definecolor{lightblue}{RGB}{224,236,247}
\definecolor{lightgreen}{RGB}{224,241,232}
\definecolor{lightamber}{RGB}{253,240,219}
\definecolor{lightgrey}{RGB}{238,238,238}
\definecolor{figred}{RGB}{190,50,40}

\newcommand{\dplus}{d^{+}}
\newcommand{\Dminus}{D^{-}}
\newcommand{\anchor}{\mbox{\textsc{Anchor}}}

\definecolor{querybg}{RGB}{254, 230, 185}  %
\definecolor{retbg}{RGB}{195, 225, 250}    %
\definecolor{genbg}{RGB}{195, 238, 212}    %

\newcommand{\querybox}[1]{\begingroup\setlength{\fboxsep}{1.8pt}\colorbox{querybg}{$\displaystyle #1$}\endgroup}
\newcommand{\retbox}[1]{\begingroup\setlength{\fboxsep}{1.8pt}\colorbox{retbg}{$\displaystyle #1$}\endgroup}
\newcommand{\genbox}[1]{\begingroup\setlength{\fboxsep}{1.8pt}\colorbox{genbg}{$\displaystyle #1$}\endgroup}

\begin{document}
\title{ANCHOR Your Data: Grounded Synthetic Supervision with Unique Support for End-to-End Retrieval-Augmented Generation}
\titlerunning{ANCHOR: Synthetic Supervision with Unique Support for RAG}
\author{Fabian Karl\orcidID{0009-0008-0079-5604}\textsuperscript{(\Envelope)} \and
Florian Matthes\orcidID{0000-0002-6667-5452}}
\authorrunning{F. Karl and F. Matthes}
\institute{Technical University of Munich, Department of Computer Science, Germany
\email{\{fabian.karl, matthes\}@tum.de}}
\maketitle              %
\begin{abstract}
Synthetic training data for retrieval-augmented generation (RAG) is usually accepted once the passage it was written from answers the generated question, and nothing checks whether that passage's neighbors in the corpus answer it just as well. When they do, the retriever is pushed to separate passages that are equally relevant, and the generator can learn to answer from plausibility instead of evidence, a failure that surfaces only once it meets the near misses a real retriever returns. We introduce \anchor{}, which instead makes \emph{unique support} the acceptance criterion, requiring that an answer follows from the positive passage and from none of its neighbors. The pipeline mines hard negatives before anything is generated, shows them to the LLM while it writes the question, and keeps an instance only if a validator confirms that requirement. Each accepted tuple $(q,a,d^+,D^-)$ trains the retriever and the generator on the same contrast, so the passage the retriever is trained to rank first is the one the generator learns to answer from, and the passages below it are the ones it learns to ignore. On three domain-specific benchmarks (PubMedQA, BioASQ, and TechQA), generators trained on \anchor{} data from unlabeled corpora outperform or achieve comparable accuracy to generators trained on human-written answers end-to-end without human training labels. Controlled context analyses trace the largest gains to confounder robustness. Natural Questions is an open-domain control where base models already start near ceiling. The same tuples fine-tune dense retrievers entirely on synthetic data, improving zero-shot retrieval across most encoder-dataset pairs and matching or outperforming human supervision on several encoders.

\end{abstract}

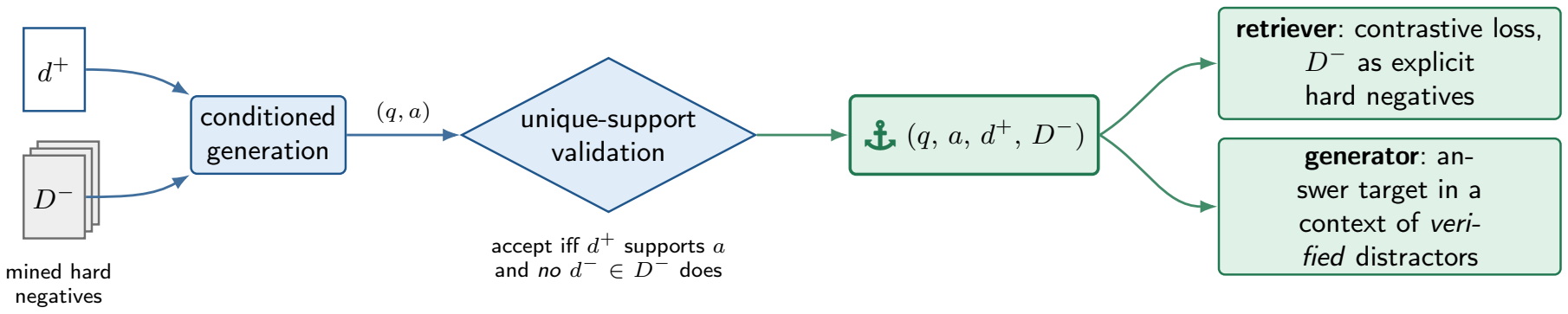
\begin{figure}[t]
\centering
\resizebox{0.98\linewidth}{!}{%
\begin{tikzpicture}[
  font=\sffamily\small,
  box/.style={draw=anchorblue,fill=lightblue,rounded corners=2pt,align=center,
              inner sep=3pt,minimum height=8mm,line width=0.7pt},
  gbox/.style={draw=anchorgreen,fill=lightgreen,rounded corners=2pt,align=center,
              inner sep=4pt,minimum height=9mm,line width=1.0pt},
  doc/.style={draw=anchorblue,fill=white,minimum width=7mm,minimum height=9.5mm,
              inner sep=1pt,line width=0.7pt,align=center},
  ndoc/.style={draw=anchorgrey,fill=lightgrey,minimum width=7mm,minimum height=9.5mm,
              inner sep=1pt,line width=0.7pt,align=center},
  val/.style={draw=anchorblue,fill=lightblue,diamond,aspect=1.9,align=center,
              font=\sffamily\footnotesize,inner sep=1pt,line width=0.7pt},
  ar/.style={-{Latex[length=2mm,width=1.5mm]},line width=0.8pt,draw=anchorblue!85},
  gar/.style={-{Latex[length=2mm,width=1.5mm]},line width=0.8pt,draw=anchorgreen!85},
  lbl/.style={font=\sffamily\scriptsize,align=center},
]

\node[doc] (dp2) at (0,0.55) {$\dplus$};
\node[ndoc] (n3) at (0.16,-0.75) {};
\node[ndoc] (n2) at (0.08,-0.83) {};
\node[ndoc] (n1) at (0.00,-0.91) {$\Dminus$};
\node[lbl,anchor=north] at (0.05,-1.55) {mined hard\\negatives};

\node[box] (gen) at (2.45,-0.20) {conditioned\\generation};
\draw[ar] (dp2.east) to[out=0,in=150] (gen.north west);
\draw[ar] (n1.east) to[out=0,in=210] (gen.south west);

\node[val] (v) [right=1.30cm of gen] {unique-support\\validation};
\draw[ar] (gen.east) -- node[lbl,inner sep=1.5pt,yshift=7.5pt] {$(q,a)$} (v.west);
\node[lbl,anchor=north,text width=3.4cm] at ([yshift=-3pt]v.south)
      {accept iff $\dplus$ supports $a$ \\ and \emph{no} $d^-\!\in\!\Dminus$ does};

\node[gbox] (tuple) [right=1.05cm of v] {\hspace{5.0mm}$(q,\,a,\,\dplus,\,\Dminus)$};
\node[anchor=west,inner sep=0pt,text=anchorgreen,font=\fontsize{10}{10}\selectfont] at ([xshift=1.8mm]tuple.west) {\faAnchor};
\draw[gar] (v.east) -- (tuple.west);

\node[box,draw=anchorgreen,fill=lightgreen,text width=3.7cm,anchor=west] (ret)
      at ([shift={(1.35,0.82)}]tuple.east)
      {\textbf{retriever}: contrastive loss,\\$\Dminus$ as explicit hard negatives};
\node[box,draw=anchorgreen,fill=lightgreen,text width=3.7cm,anchor=west] (g2)
      at ([shift={(1.35,-0.82)}]tuple.east)
      {\textbf{generator}: answer target in a\\context of \emph{verified} distractors};
\draw[gar] (tuple.east) to[out=32,in=180] (ret.west);
\draw[gar] (tuple.east) to[out=-32,in=180] (g2.west);

\end{tikzpicture}}
\caption{\textbf{\anchor{} enforces \emph{unique support} by construction.} Hard negatives
are mined \emph{before} generation and shown to the LLM while it writes the question, and a
validator accepts an instance only if no confounder supports the answer. The single
tuple $(q,a,\dplus,\Dminus)$ supervises both components. Uniqueness is therefore a property
of the generation procedure rather than something left to chance.}
\label{fig:concept}
\end{figure}

\section{Introduction}
\label{sec:intro}

Building a retrieval-augmented generation (RAG) system for a specialized domain requires supervision for two coupled decisions, which document in the corpus is relevant to a question and what a well-grounded answer to that question looks like based on that document~\cite{guu2020realm,izacard2021fid,izacard2023atlas,lewis2020rag}.
Both training signals are expensive, especially in \emph{knowledge-intensive domains} such as science, law and medicine, where annotating queries, relevance judgments and factual answers requires domain experts and where retrieval augmentation is particularly valuable.
Unsurprisingly, synthesizing supervision with a language model has become the dominant response.
For \emph{retrieval}, language models generate queries for unlabeled documents~\cite{bonifacio2022inpars,dai2023promptagator} or pseudo-labels for query-document pairs~\cite{wang2022gpl}. For \emph{question answering}, they generate question-answer pairs~\cite{alberti2019synthetic,ziegler2025craft}, and recently the two were combined into a pipeline that synthesizes data from a domain corpus and fine-tunes retriever and generator together~\cite{mao2024ragstudio}.
What they share is the criterion by which a generated instance is accepted. Its source passage has to \emph{answer} the question.

That criterion is weaker than what a RAG system needs.
It only guarantees that the positive passage $\dplus$ \emph{answers} the question $q$, not that the passages closest to $\dplus$ in the corpus do not answer it equally well, and in a redundant corpus they often do.
The property that the two training signals actually need is not answerability but \emph{unique support}. The answer should follow from $\dplus$ and from nothing else in the neighborhood the retriever searches.

On the retrieval side the label becomes ill-defined, because several documents are genuinely relevant while the contrastive training objective~\cite{karpukhin2020dpr} treats exactly one as positive and the rest as wrong~\cite{choi2026arhn}. On the generator side, when several passages in the training context support the answer, the generator is rewarded whether it reads the evidence or answers from the most plausible-looking passage, so it never learns to tell the two apart. Both models can then minimize their training loss and still fail downstream, where the generator meets the near-miss passages a real retriever returns, passages that look like the evidence but do not support the answer.

Prior synthetic pipelines enforce answerability, which is strictly weaker than uniqueness, and none of them verify the other half of the requirement, that no other passage supports the answer.
On the retrieval side, if a mined negative happens to contain the answer, it is label noise, and recent work removes such cases from existing training sets~\cite{choi2026arhn}.
On the generator side, RAFT~\cite{zhang2024raft} adds distractors to the training context and assumes they are irrelevant, but nothing guarantees they do not support the answer. Negatives are mined strictly \emph{after} generation~\cite{wang2022gpl}, so the LLM never sees the confounders while it decides what to ask about, and a post-hoc filter asks whether $\dplus$ ranks well for $q$~\cite{xu2025simrag}, not whether any other document supports the same answer. Where retriever and generator are trained jointly, the generator's context comes from a different procedure than the retriever's label~\cite{mao2024ragstudio}, so nothing guarantees the document the retriever is taught to rank first is the one that supports the generator's target answer.

We make unique support a property of the generation procedure instead of a check applied afterwards.
\anchor{} produces, for a sampled positive passage, a single tuple $(q, a, \dplus, \Dminus)$ in which the answer $a$ is supported by $\dplus$ and by no member of $\Dminus$, the mined hard negatives that we call confounders throughout.
Hard negatives are mined \emph{before} anything is generated.
The LLM is then shown the confounders while it writes the question, so it is steered toward facts that discriminate $\dplus$ from its nearest neighbors, not toward whatever the passage says first.
Finally, a validator admits an instance only if $\dplus$ supports the answer and no negative does.
Because both training signals are read off the same validated tuple, they are mutually consistent by construction (Figure~\ref{fig:concept}), which the joint pipelines of Section~\ref{sec:relatedwork} do not guarantee.
Our key contributions are:
\begin{itemize}[leftmargin=1.2em,itemsep=3pt,topsep=3pt]
\item \textbf{Unique support.} We propose \emph{unique support}, that an answer follows from its supporting passage and from no other, as an acceptance criterion for RAG training data, enforced at generation time rather than by repairing violations afterwards~\cite{choi2026arhn,moreira2024nvretriever}.
\item \textbf{Dual supervision.} One validated instance trains both components, so the passage the retriever learns to rank first is exactly the passage that supports the generator's target answer.
\item \textbf{Controlled context analysis.} Holding the generator's context fixed traces the advantage to resistance against near-miss passages.
\end{itemize}

\section{Related Work}
\label{sec:relatedwork}

\subsection{Synthetic Data for Dense Retrieval}
Query generation for unlabeled documents goes back to doc2query~\cite{nogueira2019doc2query} and has become the standard way to adapt a bi-encoder to a domain with no relevance judgments. InPars~\cite{bonifacio2022inpars,jeronymo2023inparsv2} and Promptagator~\cite{dai2023promptagator} few-shot prompt an LLM for a query per passage and keep what a filter accepts. GPL~\cite{wang2022gpl} and UDAPDR~\cite{saadfalcon2023udapdr} add cross-encoder supervision. E5-Mistral and Gecko scale the same idea to general-purpose embeddings~\cite{lee2024gecko,wang2024improving}.

All of these train contrastively, and the quality of the hard negatives decides how good the resulting embedding space is~\cite{hofstatter2021tasb,karpukhin2020dpr,qu2021rocketqa,moreira2024nvretriever,xiong2021ance}. The negatives are mined after the query is written~\cite{wang2022gpl}, so the generating LLM never sees them. Two lines of work treat the resulting label noise once it is there. ARHN~\cite{choi2026arhn} has an LLM relabel or drop answer-bearing negatives in an existing training set, and positive-aware mining~\cite{moreira2024nvretriever} discards negatives scoring too close to the positive. A third line synthesizes negatives with an LLM instead of mining them~\cite{sinha2026dontretrieve,zhang2026causalneg}. \anchor{} moves the check upstream rather than applying it downstream, by showing the confounders to the generator and accepting only instances that a validator finds uniquely supported.

\subsection{Synthetic Supervision for Question Answering in RAG}
The generator part of a RAG system needs its own supervision, because reading retrieved evidence is not the same skill as answering from parametric memory~\cite{gao2023ragsurvey,guu2020realm,izacard2021fid,lewis2020rag}, and LLMs hallucinate, attend unevenly across a context, and are pulled off course by irrelevant passages~\cite{chen2024benchmarking,liu2024lost,yoran2024robust}.
RAFT~\cite{zhang2024raft} addresses this by fine-tuning on a gold passage augmented with retrieved passages assumed irrelevant, so the model is rewarded for ignoring them.
PrismRAG~\cite{kachuee2025prismrag} sharpens the distractors by having an LLM rewrite the gold passage with altered entities, dates or locations, and Finetune-RAG and RbFT~\cite{lee2025finetunerag,tu2025rbft} train against fabricated or defective chunks. None of them verifies that a distractor fails to support the answer, and none trains the retriever. CRAFT~\cite{ziegler2025craft} synthesizes task-specific QA data from retrieved corpus documents but does not address distractors. Self-RAG and CRAG instead teach the model to critique or repair its retrieved evidence at inference time~\cite{asai2024selfrag,yan2024crag}.

The work closest to ours adapts both parts at once from an unlabeled corpus. RA-DIT~\cite{lin2024radit} tunes LLM and retriever in two separate passes over existing instruction data. PGT~\cite{krishna2023pgt} proposes, without an evaluation, to generate $\langle$passage, question, answer$\rangle$ tuples behind a consistency filter and train a ColBERT retriever and a small generator on them. RAG-Studio~\cite{mao2024ragstudio} writes a question and answer from a passage, retrieves the remaining context, and then tunes the LLM on preference pairs and the retriever on passages the LLM itself marked helpful or misleading. SimRAG~\cite{xu2025simrag} tunes only the LLM, on self-generated pairs kept when the answer appears in the top-$k$ retrieved passages. What none of them require is that the accepted instance be answerable from its passage \emph{alone}. Distractors are sampled or retrieved and never checked for support, and the retriever's positive and the generator's context are produced by separate procedures. RAG-Studio comes closest, but its passage labels are the generator's own reading, and a passage stays in the context whatever it was labeled. Our contribution is the acceptance criterion rather than broader coverage. Every distractor the generator trains against is a mined confounder that a validator has ruled non-supporting, and the retriever's positive is that same validated passage.

Exact Match and token F1~\cite{rajpurkar2016squad} track factual correctness poorly on free-form references~\cite{bulian2022tomayto,chen2020mocha,kamalloo2023evaluating}, so LLM judges have largely displaced them~\cite{es2024ragas,liu2023geval,zheng2023judging}, bringing their own biases toward longer answers~\cite{zheng2023judging}, toward candidate position~\cite{wang2024notfair}, and toward their own model family~\cite{panickssery2024llm}. Our primary judge shares a family with the model that wrote the training data, so Section~\ref{sec:diag} re-scores the main comparison with judges from two other vendors.

\section{The \anchor{} Pipeline}
\label{sec:methods}

\subsection{Task Formulation}

Let $D$ be an unlabeled target corpus. A RAG system needs a retriever
$f_\theta$ that scores passages for a query and a generator $g_\phi$ that answers
from a query and a retrieved context. Supervising the first requires pairs
$(q, d^{+})$, supervising the second triples $(q, a, C)$ with $C$ a context.
Write $\mathrm{supp}(a \mid d) = 1$ when passage $d$ holds evidence sufficient to
support answer $a$ to question $q$. Prior pipelines target
$\mathrm{supp}(a \mid d^{+}) = 1$,
which we call \emph{answerability}. \anchor{} targets the conjunction
\begin{equation}
\mathrm{supp}(a \mid d^{+}) = 1
\quad\wedge\quad
\bigwedge_{d^{-} \in D^{-}} \mathrm{supp}(a \mid d^{-}) = 0,
\label{eq:uniqueness}
\end{equation}
which we call \emph{unique support} with respect to $D^{-}$, and emits the tuple $\tau = (q, a, d^{+}, D^{-})$ with $|D^{-}| = K$ and $d^{+} \notin D^{-}$. The conjunction in Eq.~\eqref{eq:uniqueness} ranges over the mined set $D^{-}$, the $K$ passages most similar to $d^{+}$ under a dense encoder, so \anchor{} checks uniqueness locally, within the hard-negative neighborhood.

\subsection{Architecture Design}
\label{sec:architecture}

The \anchor{} pipeline operates in three stages to construct validated tuples:

\paragraph{Stage 1: hard-negative mining.}
A dense bi-encoder indexes $D$, and for every sampled positive $\dplus$ the $K$ passages
other than $\dplus$ itself with the highest embedding cosine similarity to $\dplus$ become the confounder set $\Dminus$.

\paragraph{Stage 2: conditioned generation.}
An LLM is shown $\dplus$ \emph{together with} $\Dminus$ and is tasked with generating a pair
$(q,a)$ that $\dplus$ answers and no confounder does.

\paragraph{Stage 3: unique-support validation.}
A validator LLM then inspects $(q,a)$ against $\dplus$ and against each $d^{-} \in \Dminus$ in
sequence. An instance is accepted only when the positive supports the answer and no confounder
does, i.e.\ only if Eq.~\eqref{eq:uniqueness} holds under the validator. Section~\ref{sec:mechanism} reports acceptance rates and an encoder-based audit of the accepted instances.

\subsection{Dual Supervision from One Tuple} %

One accepted tuple $\tau = \Big(\, \querybox{q},\, \genbox{a},\, \retbox{\dplus},\, \retbox{\Dminus} \,\Big)$ supervises both parts of the RAG system.
The query $q$ is shared by both training signals and anchors them to each other (hence the name), $(\dplus,\Dminus)$ is the retrieval evidence, and $a$ is the generator's target answer.

\paragraph{Retriever supervision.}
For the retriever $f_\theta$, $\tau$ provides a standard contrastive training instance~\cite{karpukhin2020dpr} where $q$ is
the anchor, $\dplus$ is the positive passage, and $\Dminus$ serves as explicit hard negatives:
\begin{equation}
\mathcal{L}_{\text{ret}}(\tau) =
-\log \frac{\exp\big(s(\querybox{q},\, \retbox{\dplus}) / \gamma\big)}
{\exp\big(s(\querybox{q},\, \retbox{\dplus}) / \gamma\big) + \displaystyle\sum_{d^{-} \in \retbox{\Dminus} } \exp\big(s(\querybox{q},\, d^{-}) / \gamma\big)}
\label{eq:mnrl}
\end{equation}
where $s$ is the cosine similarity of the encoder's embeddings and $\gamma$ a temperature.

\paragraph{Generator supervision.}
For the generator $g_\phi$, $\tau$ provides an answer target $a$ conditioned on a
permuted context $C = \pi(\{\dplus\} \cup \Dminus)$:
\begin{equation}
\mathcal{L}_{\text{gen}}(\tau) = -\sum_{t=1}^{|\genbox{a}|} \log g_\phi\big(\genbox{a_t} \mid \genbox{a_{<t}},\, \querybox{q},\, C\big),
\qquad C = \pi\Big(\{\retbox{\dplus}\} \cup \retbox{\Dminus}\Big)
\label{eq:gen}
\end{equation}
with $\pi$ a random permutation.

Because both losses read the same tuple $\tau$, retriever and generator supervision are aligned on the same gold passage. The passage the retriever is trained to rank first is the one that supports the generator's target, and the passages ranked below it are the confounders the generator is trained to ignore.

\section{Experimental Apparatus}
\label{sec:experimentalapparatus}

\subsection{Datasets}
\label{sec:datasets}
We evaluate \anchor{} on four benchmarks from three domains. Three are domain-specific corpora, PubMedQA and BioASQ (biomedical) and TechQA (enterprise IT), and cover both low- and high-resource human label regimes. Natural Questions is an open-domain benchmark with many labels used as a control. Across all four datasets, all validation and test gold passages are excluded from positive sampling before synthetic generation.

\paragraph{PubMedQA}\cite{jin2019pubmedqa} covers biomedical question
answering over PubMed abstracts.
We use the expert-annotated PQA-L subset, whose 1{,}000 questions come with a gold abstract and a long-form answer written by a domain expert, and follow the official 50/50 train/test split. From the 500 training questions we hold out 50 for validation, which leaves 450 human instances for training.
The retrieval corpus combines the 1{,}000 labeled
abstracts with the 61{,}249 unlabeled PQA-U abstracts (62{,}249 total).

\paragraph{BioASQ}\cite{tsatsaronis2015bioasq} covers open-ended biomedical factoid and summary question answering over a corpus of 27{,}943 PubMed passages (from \texttt{rag-mini-bioasq}). We use 3{,}738 human-labeled training questions, 300 validation questions, and 500 test questions, which provides a high-resource specialized benchmark.

\paragraph{TechQA}\cite{castelli2020techqa} covers enterprise IT troubleshooting over 28{,}481 IBM Technotes, where reference answers are long extractive spans from technical support documents. Partitioning the official answerable train/dev questions gives 318 human training questions, 59 validation questions, and 158 test questions, representing a low-resource non-biomedical domain.

\paragraph{Natural Questions}\cite{kwiatkowski2019nq} covers open-domain
question answering over Wikipedia passages. We use the Sentence-Transformers
version with 58{,}526 labeled questions over a 45{,}064-passage
retrieval corpus. As no fixed retrieval split exists, we split the questions into train, validation, and test at 80/10/10.

\subsection{Implementation}
\label{sec:models}
\label{sec:procedure}

All synthetic data is produced by the pipeline of Section~\ref{sec:methods} with \texttt{GPT-5-mini} as both the generating and the validating LLM. Hard negatives are mined once per corpus with \texttt{gte-base}, $K=4$ per positive. Positive passages are drawn in one fixed random order, giving nested training sets of 500, 1{,}000 and 5{,}000 accepted instances per corpus. The 5{,}000-instance set is used for all experiments unless stated otherwise. Prompts are given in the code release.\footnote{Code, prompts and data are available at \url{https://github.com/FKarl/anchor}.}
The API cost of Stage~2 generation and Stage~3 validation is about \$2.40, \$3.30, \$3.50, and \$3.50 per 1{,}000 accepted instances on NQ, PubMedQA, BioASQ, and TechQA, respectively. Hard-negative mining and fine-tuning run locally on a single GPU.

We fine-tune four dense bi-encoders (TAS-B~\cite{hofstatter2021tasb}, Contriever~\cite{izacard2022contriever}, MiniLM (\texttt{all-MiniLM-L6-v2})~\cite{reimers2019sbert,wang2020minilm}, \texttt{gte-base}~\cite{li2023gte}) and two generators, Qwen2.5-3B-Instruct and Qwen2.5-7B-Instruct~\cite{qwen2024qwen25}. For every model we select the learning rate and the number of training epochs by grid search on the validation split (50 questions on PubMedQA, 300 on BioASQ, 59 on TechQA, and 10\% on NQ). The human-supervised (\emph{Real}) baseline trains retrievers with in-batch negatives under the same contrastive objective and trains generators on gold-only contexts, as standard labeled QA corpora do not come with verified non-supporting confounders. Section~\ref{sec:mechanism} isolates the contribution of training with confounders by comparing $K=4$ against $K=0$ on identical \anchor{} tuples. The retrievers sweep $\{2\times10^{-6}, 1\times10^{-5}, 2\times10^{-5}\}$ over $\{1, 3\}$ epochs, using AdamW with 10\% linear warm-up and linear decay at batch size 32 (128 for MiniLM). The generators sweep $\{2\times10^{-4}, 1\times10^{-4}, 5\times10^{-5}\}$ over $\{1, 2\}$ epochs and are fine-tuned with QLoRA~\cite{dettmers2023qlora} (4-bit NF4 base weights, LoRA rank $16$, $\alpha=32$) at batch size 4.

\subsection{Evaluation Setup and Metrics}
\label{sec:protocol}
\label{sec:metrics}

We evaluate our synthetic data in two settings of the RAG pipeline. In the \emph{retrieval} experiments, each encoder is trained on the synthetic training split and evaluated on the validation and test splits with Recall@5 as the primary metric. Because the end-to-end generator reads exactly five passages, Recall@5 is the fraction of questions whose supporting passage reaches its context at all. We additionally report nDCG@10 and MRR@10 in Table~\ref{tab:retrieval}, where they share the sign of Recall@5 in every cell.

On the generator side we distinguish two settings. In \textbf{gold-context QA} the generator is supplied the correct supporting passage, isolating reading comprehension with the evidence already in hand. In \textbf{end-to-end RAG} it answers from the top-5 passages of a retriever trained on the same data (MiniLM throughout), so that retrieval errors propagate to the final answer. The benchmarks have free-form or multi-sentence references, on which Exact Match and token F1 penalize correct paraphrases and reward compression~\cite{bulian2022tomayto,kamalloo2023evaluating}. We therefore score answers with an LLM judge. The judge, \texttt{GPT-5-mini}, sees the question, the reference and the generated answer and returns a single boolean through a constrained output schema. \emph{Judged accuracy} is the fraction it marks correct. Section~\ref{sec:diag} repeats the main comparison with two other judges.
Judging is performed on a fixed sample of 500 test questions on PubMedQA, NQ, and BioASQ, and on all 158 test questions on TechQA, and the sample is identical across all models and seeds.
All training and evaluation ran on a single NVIDIA H100 (94\,GB). Every fine-tuned model is trained with three seeds (42, 43, 44), and we report means with standard deviations. Significance is assessed with a paired bootstrap over the test questions shared by the compared setups ($10^4$ resamples, ${}^{***}p<0.001$, ${}^{**}p<0.01$, ${}^{*}p<0.05$). For judged accuracy we also resample the training seeds, so seed variance counts toward the $p$-value.

\section{Results}
\label{sec:results}

We report retrieval (Section~\ref{sec:retrieval}), generation with gold context and end-to-end (Section~\ref{sec:e2e}), a controlled decomposition of the end-to-end gain with component ablations (Section~\ref{sec:mechanism}), and judge robustness (Section~\ref{sec:diag}).

\subsection{Retrieval}
\label{sec:retrieval}

\begin{table}[tb]
\centering
\setlength{\abovecaptionskip}{2pt}\setlength{\belowcaptionskip}{2pt}
\caption{\textbf{Retrieval.} Recall@5 as mean over 3 seeds (standard deviations are at most $0.010$ and omitted). Encoders are ordered left to right by zero-shot strength on PubMedQA/NQ. The $\Delta$ rows are \anchor{} $-$ zero-shot under three metrics, with ${}^{***}p<0.001$, ${}^{**}p<0.01$, and ${}^{*}p<0.05$. Bold marks the best setup per column, and $\dagger$ marks encoders that list NQ in their pre-training mixture.}
\label{tab:retrieval}
\scriptsize\setlength{\tabcolsep}{3pt}
\resizebox{\textwidth}{!}{
\begin{tabular}{lcccccccc}
\toprule
 & \multicolumn{4}{c}{Natural Questions} & \multicolumn{4}{c}{PubMedQA} \\
\cmidrule(lr){2-5}\cmidrule(lr){6-9}
Training & TAS-B & Contr. & MiniLM$^\dagger$ & gte$^\dagger$ & TAS-B & Contr. & MiniLM & gte \\
\midrule
0-shot   & 0.775 & 0.839 & 0.889 & \textbf{0.909} & 0.738 & 0.874 & 0.916 & \textbf{0.978} \\
Real     & \textbf{0.853} & \textbf{0.877} & 0.892 & 0.888 & \textbf{0.859} & 0.899 & \textbf{0.930} & 0.942 \\
\anchor{} & 0.809 & 0.866 & \textbf{0.897} & 0.847 & 0.791 & \textbf{0.903} & 0.923 & 0.951 \\
\midrule
$\Delta$ Recall@5 & $+.034^{***}$ & $+.027^{***}$ & $+.008^{***}$ & $-.061^{***}$ & $+.053^{***}$ & $+.029^{***}$ & $+.007$ & $-.027^{***}$ \\
$\Delta$ nDCG@10 & $+.035^{***}$ & $+.027^{***}$ & $+.007^{***}$ & $-.050^{***}$ & $+.061^{***}$ & $+.030^{***}$ & $+.020^{*}$ & $-.047^{***}$ \\
$\Delta$ MRR@10 & $+.037^{***}$ & $+.029^{***}$ & $+.008^{***}$ & $-.049^{***}$ & $+.064^{***}$ & $+.032^{***}$ & $+.026^{*}$ & $-.058^{***}$ \\
\midrule
 & \multicolumn{4}{c}{BioASQ} & \multicolumn{4}{c}{TechQA} \\
\cmidrule(lr){2-5}\cmidrule(lr){6-9}
Training & TAS-B & Contr. & MiniLM & gte & TAS-B & Contr. & MiniLM & gte \\
\midrule
0-shot   & 0.528 & 0.628 & 0.570 & 0.692 & 0.532 & 0.595 & 0.601 & 0.563 \\
Real     & \textbf{0.693} & \textbf{0.708} & \textbf{0.676} & \textbf{0.694} & 0.574 & 0.570 & 0.669 & 0.629 \\
\anchor{} & 0.615 & 0.675 & 0.637 & 0.659 & \textbf{0.614} & \textbf{0.652} & \textbf{0.671} & \textbf{0.675} \\
\midrule
$\Delta$ Recall@5 & $+.087^{***}$ & $+.047^{***}$ & $+.067^{***}$ & $-.033^{**}$ & $+.082^{**}$ & $+.057^{*}$ & $+.070^{***}$ & $+.112^{***}$ \\
$\Delta$ nDCG@10 & $+.084^{***}$ & $+.043^{***}$ & $+.058^{***}$ & $-.027^{***}$ & $+.104^{***}$ & $+.059^{**}$ & $+.069^{***}$ & $+.151^{***}$ \\
$\Delta$ MRR@10 & $+.092^{***}$ & $+.048^{***}$ & $+.058^{***}$ & $-.020^{***}$ & $+.106^{***}$ & $+.053^{*}$ & $+.064^{***}$ & $+.159^{***}$ \\
\bottomrule
\end{tabular}
}
\end{table}

Table~\ref{tab:retrieval} reports Recall@5 for the four encoders across all four corpora. \anchor{} improves the zero-shot encoder in 13 of the 16 cells, 12 of them significantly. On PubMedQA, NQ, and BioASQ, gains are largest on the weaker encoders, with $+0.087$ on BioASQ/TAS-B and $+0.067$ on BioASQ/MiniLM, and shrink to under a point on NQ/MiniLM ($+0.008$) and PubMedQA/MiniLM ($+0.007$, where nDCG@10 and MRR@10 still improve).
On \texttt{gte-base}, the mining encoder, fine-tuning degrades Recall@5 on the three corpora where it already starts strongest ($0.909$ on NQ, $0.978$ on PubMedQA, $0.692$ on BioASQ), where human pairs also degrade or stall it. On TechQA, however, where \texttt{gte-base} starts with large headroom ($0.563$), the pattern reverses completely. \anchor{} improves \texttt{gte-base} by $+0.112$ Recall@5, $+0.151$ nDCG@10, and $+0.159$ MRR@10, its largest gain of any encoder, which shows that self-mined supervision can deliver large gains when the mining encoder has domain headroom rather than always degrading the miner.

Compared to human supervision without using any labeled queries, \anchor{} matches or outperforms Real on all four encoders on TechQA, with a lead of up to $+0.082$ Recall@5 on Contriever and $+0.046$ on \texttt{gte-base}, and also leads in nDCG@10 on all four encoders. It stays within $0.011$ of Real on Contriever and MiniLM on PubMedQA and NQ, wins PubMedQA/Contriever and NQ/MiniLM, and trails the 3{,}738-pair human set on BioASQ by $0.033$ to $0.078$ while still delivering strong zero-shot gains on all three non-miner encoders.

\subsection{Question Answering and End-to-End RAG}
\label{sec:e2e}

\begin{table}[tb]
\centering
\setlength{\abovecaptionskip}{2pt}\setlength{\belowcaptionskip}{2pt}
\caption{\textbf{Generator accuracy with gold context and end-to-end.} Judged accuracy (\texttt{GPT-5-mini}) at two generator sizes, 3-seed means $\pm$ sd. \emph{Gold} supplies the supporting passage, and \emph{E2E} feeds the top-5 passages of the retriever trained on the same data (MiniLM). Human training budgets for Real are 450 (PubMedQA), 3{,}738 (BioASQ), 318 (TechQA), and 46{,}821 (NQ), while \anchor{} uses 5{,}000 synthetic tuples with zero human training labels. $\Delta$ is \anchor{} $-$ Real.}
\label{tab:qa}
\scriptsize\setlength{\tabcolsep}{4pt}
\begin{tabular}{llcccc}
\toprule
 & & \multicolumn{2}{c}{Qwen2.5-3B} & \multicolumn{2}{c}{Qwen2.5-7B} \\
\cmidrule(lr){3-4}\cmidrule(lr){5-6}
Dataset & Training & Gold & E2E & Gold & E2E \\
\midrule
\multirow{4}{*}{PubMedQA}
& 0-shot & $0.580$ & $0.462$ & $0.680$ & $0.508$ \\
& Real   & $0.663${\scriptsize$\pm$.012} & $0.480${\scriptsize$\pm$.018} & $0.688${\scriptsize$\pm$.007} & $0.581${\scriptsize$\pm$.015} \\
& \anchor{} & $\mathbf{0.706}${\scriptsize$\pm$.047} & $\mathbf{0.597}${\scriptsize$\pm$.028} & $\mathbf{0.737}${\scriptsize$\pm$.011} & $\mathbf{0.658}${\scriptsize$\pm$.035} \\
& \quad $\Delta$ vs.\ Real & $+0.043$ & $+0.117^{***}$ & $+0.049^{*}$ & $+0.077^{**}$ \\
\midrule
\multirow{4}{*}{BioASQ}
& 0-shot & $0.704$ & $0.500$ & $0.756$ & $0.554$ \\
& Real   & $0.721${\scriptsize$\pm$.006} & $0.628${\scriptsize$\pm$.009} & $\mathbf{0.787}${\scriptsize$\pm$.010} & $\mathbf{0.683}${\scriptsize$\pm$.016} \\
& \anchor{} & $\mathbf{0.787}${\scriptsize$\pm$.009} & $\mathbf{0.645}${\scriptsize$\pm$.011} & $0.781${\scriptsize$\pm$.016} & $0.677${\scriptsize$\pm$.009} \\
& \quad $\Delta$ vs.\ Real & $+0.065^{***}$ & $+0.017$ & $-0.005$ & $-0.005$ \\
\midrule
\multirow{4}{*}{TechQA}
& 0-shot & $0.462$ & $0.272$ & $0.506$ & $0.367$ \\
& Real   & $\mathbf{0.719}${\scriptsize$\pm$.007} & $0.373${\scriptsize$\pm$.000} & $\mathbf{0.778}${\scriptsize$\pm$.011} & $0.449${\scriptsize$\pm$.006} \\
& \anchor{} & $0.479${\scriptsize$\pm$.024} & $\mathbf{0.430}${\scriptsize$\pm$.011} & $0.584${\scriptsize$\pm$.031} & $\mathbf{0.462}${\scriptsize$\pm$.019} \\
& \quad $\Delta$ vs.\ Real & $-0.241^{***}$ & $+0.057$ & $-0.194^{***}$ & $+0.013$ \\
\midrule
\multirow{4}{*}{NQ}
& 0-shot & $0.831$ & $0.743$ & $0.872$ & $\mathbf{0.791}$ \\
& Real   & $0.849${\scriptsize$\pm$.003} & $0.746${\scriptsize$\pm$.008} & $0.857${\scriptsize$\pm$.007} & $0.777${\scriptsize$\pm$.001} \\
& \anchor{} & $\mathbf{0.862}${\scriptsize$\pm$.005} & $\mathbf{0.754}${\scriptsize$\pm$.010} & $\mathbf{0.874}${\scriptsize$\pm$.009} & $0.784${\scriptsize$\pm$.006} \\
& \quad $\Delta$ vs.\ Real & $+0.013$ & $+0.008$ & $+0.017$ & $+0.007$ \\
\bottomrule
\end{tabular}
\end{table}

Table~\ref{tab:qa} reports judged accuracy with gold context and end-to-end. On PubMedQA the \anchor{}-trained generator leads in all four cells, and the margin is larger once the context has to be retrieved. With the gold passage supplied it is ahead of Real by $0.043$ at 3B (not significant) and $0.049$ at 7B ($p<0.05$), and end-to-end, reading the five passages a trained MiniLM returns, by $0.117$ ($p<0.001$) and $0.077$ ($p<0.01$). The MiniLM checkpoints behind those rows reach Recall@5 of $0.916$, $0.930$ and $0.923$, so the gold passage enters the context about equally often in every setup. Section~\ref{sec:mechanism} decomposes the end-to-end difference.

At 7B with gold context, Real adds $0.008$ over the untrained model ($0.680 \to 0.688$) and \anchor{} adds $0.057$. \anchor{} trains on ten times more instances than Real on PubMedQA, so we repeated the training at smaller sizes. At 3B with gold context, \anchor{} reaches $0.706$ at 5{,}000 instances, $0.676$ at 1{,}000 (Table~\ref{tab:ablation}) and $0.696$ at 500, the last comparable in size to Real, which reaches $0.663$.

On \textbf{BioASQ}, the human baseline benefits from 3{,}738 expert-labeled training pairs, a label budget rarely available in domain-specific settings, and a $0.039$ higher MiniLM Recall@5. Even so, \anchor{} with zero human training labels outperforms Real on 3B gold context by $+0.065$ ($p<0.001$) and achieves comparable end-to-end accuracy at both scales, with $0.645$ vs.\ $0.628$ at 3B ($+0.145$ over zero-shot) and $0.781$ vs.\ $0.787$ gold and $0.677$ vs.\ $0.683$ end-to-end at 7B ($+0.123$ over zero-shot). Scaling across nested \anchor{} sets on BioASQ is monotonic at 3B, from $0.589$ to $0.613$ to $0.645$ end-to-end and from $0.749$ to $0.765$ to $0.787$ gold for 500, 1{,}000, and 5{,}000 tuples. On \textbf{TechQA}, Real dominates on clean gold context ($0.719$ vs.\ $0.479$ at 3B and $0.778$ vs.\ $0.584$ at 7B) by learning to copy TechQA's verbatim extractive spans, reaching $0.257$ gold Exact Match compared to $0.044$ for \anchor{} at 3B. Once retrieved passages enter the context, however, Real collapses by $0.346$ at 3B and $0.328$ at 7B, while \anchor{} drops only $0.049$ and $0.122$ and overtakes Real end-to-end at both scales ($+0.057$ at 3B and $+0.013$ at 7B, and $+0.158$ and $+0.095$ over zero-shot).

On NQ no setup separates from the others. Real and \anchor{} stay within $0.017$ in every cell, none of the four differences is significant ($p=0.44$, $0.67$, $0.31$, $0.69$), and the best end-to-end system is the 7B model with no fine-tuning at all ($0.791$). With gold context the 3B and 7B models already reach $0.831$ and $0.872$ before any fine-tuning.

\subsection{Controlled Context Analysis and Ablations}
\label{sec:mechanism}

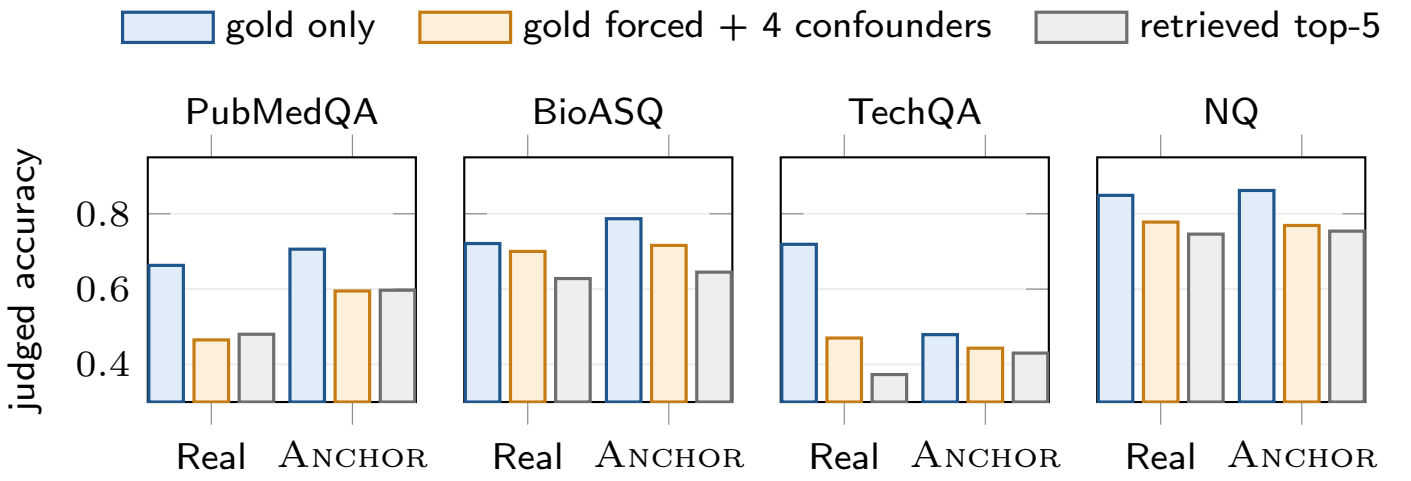
\begin{figure}[tb]
\centering
\begin{tikzpicture}
\begin{groupplot}[
  group style={group size=4 by 1, horizontal sep=0.32cm},
  width=0.275\linewidth, height=3.2cm,
  ybar, /pgf/bar width=6.5pt,
  symbolic x coords={r, a},
  xtick=data, xticklabels={Real, \anchor{}}, enlarge x limits=0.45,
  ymin=0.3, ymax=0.95,
  ymajorgrids, grid style={lightgrey},
  tick label style={font=\sffamily\scriptsize}, label style={font=\sffamily\scriptsize},
  title style={font=\sffamily\scriptsize, yshift=-4pt},
  area legend,
]
\nextgroupplot[title={PubMedQA}, ylabel={judged accuracy},
  legend to name=decomplegend, legend columns=3,
  legend style={font=\sffamily\scriptsize, draw=none, /tikz/every even column/.append style={column sep=6pt}}]
\addplot[fill=lightblue, draw=anchorblue, line width=0.6pt] coordinates {(r,0.663) (a,0.706)};
\addplot[fill=lightamber, draw=anchoramber, line width=0.6pt] coordinates {(r,0.465) (a,0.595)};
\addplot[fill=lightgrey, draw=anchorgrey, line width=0.6pt] coordinates {(r,0.480) (a,0.597)};
\legend{gold only, gold forced + 4 confounders, retrieved top-5}
\nextgroupplot[title={BioASQ}, yticklabels={}]
\addplot[fill=lightblue, draw=anchorblue, line width=0.6pt] coordinates {(r,0.721) (a,0.787)};
\addplot[fill=lightamber, draw=anchoramber, line width=0.6pt] coordinates {(r,0.700) (a,0.716)};
\addplot[fill=lightgrey, draw=anchorgrey, line width=0.6pt] coordinates {(r,0.628) (a,0.645)};
\nextgroupplot[title={TechQA}, yticklabels={}]
\addplot[fill=lightblue, draw=anchorblue, line width=0.6pt] coordinates {(r,0.719) (a,0.479)};
\addplot[fill=lightamber, draw=anchoramber, line width=0.6pt] coordinates {(r,0.470) (a,0.443)};
\addplot[fill=lightgrey, draw=anchorgrey, line width=0.6pt] coordinates {(r,0.373) (a,0.430)};
\nextgroupplot[title={NQ}, yticklabels={}]
\addplot[fill=lightblue, draw=anchorblue, line width=0.6pt] coordinates {(r,0.849) (a,0.862)};
\addplot[fill=lightamber, draw=anchoramber, line width=0.6pt] coordinates {(r,0.778) (a,0.769)};
\addplot[fill=lightgrey, draw=anchorgrey, line width=0.6pt] coordinates {(r,0.746) (a,0.754)};
\end{groupplot}
\node[anchor=south, yshift=14pt] at ($(group c1r1.north east)!0.5!(group c4r1.north west)$) {\pgfplotslegendfromname{decomplegend}};
\end{tikzpicture}
\caption{\textbf{Context decomposition} (Qwen2.5-3B). The same generators read the gold passage alone, the gold passage guaranteed present next to the top four non-gold retrieved passages, and the ordinary retrieved top-5. The retriever cannot fail in the middle condition, so the drop from the first bar to the second isolates the cost of the confounders.}
\label{fig:decomp}
\end{figure}
End-to-end differences can come from retrieval, when the gold passage is not returned, or from generation, when it is returned but not used. To separate the two we control the context instead of retrieving it (Figure~\ref{fig:decomp}).
In the \emph{gold forced} condition the supporting passage is placed first and the remaining four slots hold the top four non-gold passages returned by that arm's own seed-matched MiniLM retriever, isolating generation from retrieval failure. The design follows the matched-control logic of Repantis et al.~\cite{repantis2026competition}, which isolates passage competition from context length, whereas here it is isolated from retrieval failure.

On PubMedQA, moving from gold-only to gold-forced context costs the human-supervised generator $0.198$ and the \anchor{}-supervised one $0.111$, and the actually retrieved context then lies within $0.015$ of the forced one for both setups. In the forced condition \anchor{} leads by $0.130$ ($p<0.001$). On TechQA, adding four retrieved confounders drops Real by $0.249$, from $0.719$ to $0.470$, and by $0.346$ to retrieved top-5 at $0.373$. In contrast, \anchor{} starts lower on gold at $0.479$ and drops only $0.036$ to forced at $0.443$ and $0.049$ to top-5 at $0.430$. On BioASQ, \anchor{} stays ahead of Real across gold ($0.787$ vs.\ $0.721$), forced ($0.716$ vs.\ $0.700$), and retrieved top-5 ($0.645$ vs.\ $0.628$). On NQ the gold-to-forced drop is $0.071$ for Real and $0.093$ for \anchor{}.

In a no-gold condition, with the supporting passage removed entirely, Real and \anchor{} score $0.308$ vs.\ $0.343$ on PubMedQA, $0.375$ vs.\ $0.337$ on BioASQ, and $0.116$ vs.\ $0.253$ on TechQA, where Real's extractive copying breaks down without the gold document.

\begin{table}[tb]
\centering
\setlength{\abovecaptionskip}{2pt}\setlength{\belowcaptionskip}{2pt}
\caption{\textbf{Component ablations} at matched size (1{,}000 instances, 3B generator). \emph{$-$ negative component} removes the mined confounders from the generating LLM's context and from fine-tuning, where they serve as distractors and hard negatives, and \emph{$-$ validation} keeps every generated instance. R@5 is MiniLM fine-tuned on each variant's own data, while End-to-end evaluates every generator with the fixed seed-matched 5{,}000-instance \anchor{} MiniLM checkpoint. $\Delta$ is against \anchor{} at 1k. Means $\pm$ sd over three seeds.}
\label{tab:ablation}
\scriptsize\setlength{\tabcolsep}{2.5pt}
\begin{tabular}{llccc}
\toprule
Dataset & Variant & R@5 & QA gold & End-to-end \\
\midrule
\multirow{3}{*}{PubMedQA}
& \anchor{} full (1k) & 0.925 & $0.676${\scriptsize$\pm$.043} & $0.599${\scriptsize$\pm$.046} \\
& $-$ validation & 0.928 & $0.714${\scriptsize$\pm$.026} ($+0.038$) & $0.581${\scriptsize$\pm$.032} ($-0.018$) \\
& $-$ negative component & 0.922 & $0.651${\scriptsize$\pm$.010} ($-0.025$) & $0.525${\scriptsize$\pm$.034} ($-0.073^{*}$) \\
\midrule
\multirow{3}{*}{BioASQ}
& \anchor{} full (1k) & 0.597 & $0.765${\scriptsize$\pm$.004} & $0.613${\scriptsize$\pm$.006} \\
& $-$ validation & 0.599 & $0.745${\scriptsize$\pm$.002} ($-0.019$) & $0.611${\scriptsize$\pm$.014} ($-0.002$) \\
& $-$ negative component & 0.599 & $0.759${\scriptsize$\pm$.003} ($-0.006$) & $0.585${\scriptsize$\pm$.011} ($-0.027$) \\
\midrule
\multirow{3}{*}{TechQA}
& \anchor{} full (1k) & 0.624 & $0.481${\scriptsize$\pm$.022} & $0.437${\scriptsize$\pm$.022} \\
& $-$ validation & 0.627 & $0.492${\scriptsize$\pm$.031} ($+0.011$) & $0.422${\scriptsize$\pm$.013} ($-0.015$) \\
& $-$ negative component & 0.610 & $0.559${\scriptsize$\pm$.007} ($+0.078^{*}$) & $0.418${\scriptsize$\pm$.025} ($-0.019$) \\
\midrule
\multirow{3}{*}{NQ}
& \anchor{} full (1k) & 0.893 & $0.831${\scriptsize$\pm$.000} & $0.748${\scriptsize$\pm$.011} \\
& $-$ validation & 0.893 & $0.825${\scriptsize$\pm$.008} ($-0.007$) & $0.731${\scriptsize$\pm$.010} ($-0.017$) \\
& $-$ negative component & 0.891 & $0.833${\scriptsize$\pm$.006} ($+0.002$) & $0.741${\scriptsize$\pm$.003} ($-0.008$) \\
\bottomrule
\end{tabular}
\end{table}

To separate the contributions of the individual pipeline components, Table~\ref{tab:ablation} removes one at a time and holds every setup at 1{,}000 instances. The R@5 column reports MiniLM fine-tuned on each variant's own 1{,}000-instance set and shows that retrieval changes little. All end-to-end rows share the same fixed seed-matched 5{,}000-instance \anchor{} MiniLM retriever, so their differences are due to the generator alone. Dropping the negative component lowers end-to-end accuracy across all four datasets by $0.073$ on PubMedQA ($p<0.05$), $0.027$ on BioASQ, $0.019$ on TechQA, and $0.008$ on NQ. On TechQA it also lowers R@5 by $0.014$ while raising gold-only accuracy by $+0.078$. Dropping validation changes little at 1{,}000 instances, with end-to-end differences of $-0.018$ on PubMedQA, $-0.002$ on BioASQ, $-0.015$ on TechQA, and $-0.017$ on NQ. On PubMedQA $99.5\%$ of conditioned generations already pass validation, leaving the two datasets nearly identical.

To isolate the role of confounders during generator training from question generation itself, we hold the 5{,}000 accepted tuples fixed and train the 3B generator with gold-only contexts ($K=0$) versus verified confounders ($K=4$). Removing confounders costs $0.075$ end-to-end on PubMedQA ($0.522$ vs.\ $0.597$, $p=0.001$), while gold accuracy stays unchanged at $0.722$ vs.\ $0.706$. It also costs $0.032$ on BioASQ ($0.613$ vs.\ $0.645$, $p=0.019$) and $0.013$ on NQ ($0.741$ vs.\ $0.754$). On TechQA, $K=0$ lifts gold-only accuracy by $+0.154$ ($0.633$ vs.\ $0.479$) while leaving end-to-end accuracy unchanged at $0.430$, confirming that single-passage optimization does not transfer to noisy retrieved contexts.

In an additional experiment we investigate the generated datasets themselves with the zero-shot \texttt{gte-base} encoder that also mined the confounders.
We define \emph{separability} as the fraction of instances whose $\dplus$ outranks all mined confounders for the generated question, a retrieval-side proxy for unique support that does not depend on the validator.
Validation and conditioning matter on different corpora. On NQ and TechQA, validation provides the larger separability lift. It raises NQ from $0.864$ unvalidated to $0.952$ and TechQA from $0.863$ unvalidated to $0.885$ ($0.881$ unconditioned, $0.894$ at 5k). On PubMedQA and BioASQ, conditioning drives separability. It lifts PubMedQA from $0.929$ unconditioned to $0.958$ ($0.961$ unvalidated) and BioASQ from $0.833$ unconditioned to $0.873$ ($0.865$ unvalidated, $0.880$ at 5k). Conditioning raises the share of generated instances that pass validation across all four corpora, from $0.715$ to $0.757$ on NQ, $0.971$ to $0.995$ on PubMedQA, $0.770$ to $0.866$ on BioASQ, and $0.746$ to $0.814$ on TechQA ($p<0.001$ on all four). Question diversity, measured as the mean pairwise cosine distance between \texttt{gte-base} question embeddings, is unchanged by the ablations, staying within $0.01$ of $0.30$ on NQ, $0.28$ on PubMedQA, $0.27$ on BioASQ, and $0.23$ on TechQA.

\subsection{Judge Robustness}
\label{sec:diag}

\begin{table}[tb]
\centering
\caption{\textbf{The same outputs scored by three judges.} End-to-end RAG, Qwen2.5-3B, across all four benchmarks (3-seed means where only the judge differs, using the $n=397$ NQ E2E items with saved predictions and one Real query rejected by \texttt{GPT-5-mini}'s content filter). Agreement is on individual verdicts against the primary judge (\texttt{GPT-5-mini}), reported as raw agreement / Cohen's $\kappa$.}
\label{tab:judgeagree}
\scriptsize\setlength{\tabcolsep}{4pt}
\begin{tabular}{llccc}
\toprule
Dataset & Setup / Stat & GPT-5-mini & Claude Haiku 4.5 & Gemini 3.5 Flash-Lite \\
\midrule
\multirow{4}{*}{PubMedQA}
& Real & $0.480$ & $0.434$ & $0.575$ \\
& \anchor{} & $\mathbf{0.597}$ & $\mathbf{0.573}$ & $\mathbf{0.663}$ \\
& \quad $\Delta$ \anchor{} $-$ Real & $+0.117^{***}$ & $+0.139^{***}$ & $+0.089^{**}$ \\
& Agree / Cohen's $\kappa$ & --- & $0.846$ / $0.687$ & $0.803$ / $0.592$ \\
\midrule
\multirow{4}{*}{BioASQ}
& Real & $0.628$ & $0.627$ & $0.701$ \\
& \anchor{} & $\mathbf{0.645}$ & $\mathbf{0.631}$ & $\mathbf{0.710}$ \\
& \quad $\Delta$ \anchor{} $-$ Real & $+0.017$ & $+0.005$ & $+0.009$ \\
& Agree / Cohen's $\kappa$ & --- & $0.931$ / $0.851$ & $0.917$ / $0.813$ \\
\midrule
\multirow{4}{*}{TechQA}
& Real & $0.373$ & $\mathbf{0.331}$ & $\mathbf{0.447}$ \\
& \anchor{} & $\mathbf{0.430}$ & $0.253$ & $0.401$ \\
& \quad $\Delta$ \anchor{} $-$ Real & $+0.057$ & $-0.078$ & $-0.046$ \\
& Agree / Cohen's $\kappa$ & --- & $0.816$ / $0.603$ & $0.830$ / $0.651$ \\
\midrule
\multirow{4}{*}{NQ}
& Real & $0.750$ & $\mathbf{0.736}$ & $0.762$ \\
& \anchor{} & $\mathbf{0.752}$ & $0.728$ & $0.762$ \\
& \quad $\Delta$ \anchor{} $-$ Real & $+0.002$ & $-0.008$ & $+0.000$ \\
& Agree / Cohen's $\kappa$ & --- & $0.964$ / $0.907$ & $0.971$ / $0.922$ \\
\bottomrule
\end{tabular}
\end{table}

Since judged results depend on the judge, and ours also generated the training data, we re-scored the saved end-to-end answers from both main setups across all four benchmarks with \texttt{Claude Haiku 4.5} and \texttt{Gemini 3.5 Flash-Lite} (Table~\ref{tab:judgeagree}).
On \textbf{PubMedQA}, \textbf{BioASQ}, and \textbf{NQ}, the judges differ in overall leniency, yet the conclusions hold across all three families. \anchor{} beats Real by $+0.117^{***}$, $+0.139^{***}$, and $+0.089^{**}$ on PubMedQA ($\kappa$ from $0.59$ to $0.69$), consistently edges Real on BioASQ ($+0.017$, $+0.005$, $+0.009$, with $\kappa$ from $0.81$ to $0.85$), and ties Real on NQ ($+0.002$, $-0.008$, $+0.000$, all $p \ge 0.74$) with near-perfect cross-family agreement ($96$ to $97\%$, $\kappa$ from $0.91$ to $0.92$).
On \textbf{TechQA}, however, multi-judge scoring reveals a real answer-style boundary ($\kappa$ from $0.60$ to $0.65$). Because TechQA's references are long verbatim Technote spans, Real achieves higher lexical overlap, with end-to-end Token F1 of $0.340$ and EM of $0.103$, than \anchor{}'s abstractive paraphrases at Token F1 $0.259$ and EM $0.030$. While \texttt{GPT-5-mini} favors \anchor{} by $+0.057$, \texttt{Gemini} ($-0.046$) and \texttt{Claude Haiku 4.5} ($-0.078$) favor Real's closer verbatim match, with no significant loss for \anchor{} under either judge. On abstractive and factoid QA (PubMedQA, BioASQ, NQ) the evaluation is judge-invariant, while on long extractive spans judge family interacts with answer style.

\section{Discussion}
\label{sec:discussion}

\paragraph{Supervision quality matters alongside scale.}
A RAG generator must answer from evidence while ignoring passages that are topically similar. Neither an answerable synthetic pair nor an expert annotation supervises this distinction, but unique support does. On PubMedQA, 500 \anchor{} instances already reach $0.696$ judged accuracy with gold context against $0.663$ for the 450 expert-written ones, while the full 5{,}000-instance set adds only $0.010$ on top. On BioASQ, scaling from 500 to 5{,}000 tuples yields monotonic end-to-end gains ($0.589 \to 0.613 \to 0.645$) and matches the accuracy of 3{,}738 human-labeled training pairs within $0.005$ at 7B while leading by $+0.017$ at 3B, using zero human training labels. Because domain-specific tasks rarely have thousands of expert-annotated training examples, reaching that level of performance from an unlabeled corpus alone is already a strong practical result. What the supervision provides, a locally checked contrast against confounders, matters alongside data volume.

\paragraph{Gains are largest where the base model has headroom.}
In retrieval, \anchor{} helps encoders with room to improve and turns negative on \texttt{gte-base} on the three corpora where it already starts strongest ($0.909$ NQ, $0.978$ PubMedQA, $0.692$ BioASQ), where human pairs also degrade or stall it. On TechQA, where \texttt{gte-base} starts at $0.563$, \anchor{} lifts it by $+0.112^{***}$ Recall@5 and matches or outperforms human supervision on all four encoders, which shows that self-mined supervision can yield large gains when the mining encoder has domain headroom rather than always degrading the miner. Generation follows the same headroom pattern. \anchor{} achieves large gains over zero-shot across all three specialized domains (PubMedQA, BioASQ, TechQA) and beats human supervision on PubMedQA. On NQ, where the untuned 3B and 7B models already reach $0.831$ and $0.872$ gold, all setups tie.

\paragraph{The benefit appears under realistic context.}
With the gold passage alone, \anchor{} is only $0.043$ ahead of human supervision at 3B on PubMedQA, and trails Real by $0.241$ on TechQA. Once four retrieved confounders sit beside the gold passage, the PubMedQA lead widens to $0.130^{***}$, and removing confounders during generator training ($K=0$) hurts end-to-end accuracy significantly on both PubMedQA ($-0.075^{**}$) and BioASQ ($-0.032^{*}$). On TechQA, Real still leads slightly in gold-forced ($0.470$ vs.\ $0.443$) and $K=0$ leaves \anchor{}'s end-to-end score unchanged ($0.430$) despite lifting gold accuracy by $+0.154^{**}$, yet Real suffers a severe $-0.346$ collapse from gold to end-to-end, while \anchor{} drops only $-0.049$. While gold-context evaluation already shows a strong BioASQ gain ($+0.065^{***}$), it hides the main end-to-end behavior on PubMedQA and TechQA.

\paragraph{Validation and conditioning matter on different data.}
Conditioning on mined confounders raises validation pass rates significantly across all four corpora ($+2.4$ to $+9.6$ points). Their intrinsic roles vary by corpus, as validation provides the larger separability lift on NQ ($0.864 \to 0.952$) and TechQA ($0.863 \to 0.885$), while conditioning drives separability on PubMedQA ($0.929 \to 0.958$) and BioASQ ($0.833 \to 0.873$). Uniqueness thus benefits from both steering the question writer with confounders and validating against them.

\section{Conclusion}
\label{sec:conclusion}
\anchor{} replaces the answerability check of prior synthetic pipelines with unique support against mined hard negatives and reads both training signals off the same validated tuple. Across three domain-specific benchmarks (PubMedQA, BioASQ, and TechQA), the consequence is strong end-to-end RAG performance without human training labels. \anchor{} substantially outperforms human supervision on PubMedQA, reaches the level of 3{,}738 expert-labeled training pairs on BioASQ (a label budget rarely available in specialized domains, staying within $0.005$ at 7B and $+0.017$ ahead at 3B), and avoids the severe retrieval-context collapse of human-trained extractive models on TechQA (Table~\ref{tab:qa}). The same tuples improve zero-shot dense retrieval in 13 of 16 encoder-dataset pairs and match or outperform human supervision on all four encoders on TechQA (Table~\ref{tab:retrieval}). The practical lesson is that a RAG generator should be trained and evaluated with the near misses it will actually meet, and audited across judge families when reference answers are long extractive spans. Natural extensions are multi-positive validation against the neighborhood, training generators to abstain when no retrieved passage answers the question, and unique support as an acceptance criterion in existing synthetic pipelines~\cite{mao2024ragstudio,zhang2024raft}.

\section*{Limitations}
Our evaluation covers four English corpora across three domains (biomedical, enterprise IT, and open-domain), one generator family, and one generating LLM. Primary judged accuracies rely on an LLM judge from the family that generated the training data. While the PubMedQA, BioASQ, and NQ conclusions hold across two external judge families, TechQA shows judge-family sensitivity because \anchor{} produces abstractive paraphrases rather than verbatim extractive spans (Section~\ref{sec:diag}). Because the positive passage is always present during generator training, \anchor{} does not train the model to say when a question cannot be answered from the retrieved passages. Without the gold passage, \anchor{} generators still answer $25$ to $34\%$ of questions correctly from prior knowledge or partial clues, so adding unanswerable examples during training is a natural next step. Finally, unique support is checked only against the $K=4$ mined neighbors by an LLM validator. A zero-shot encoder independent of the validator ranks $\dplus$ above all mined confounders for $88$ to $96\%$ of accepted instances across the four corpora, though human annotation of validator false-acceptance rates and larger neighborhoods remain to be explored.

\begin{credits}
\subsubsection{\discintname}
The authors have no competing interests to declare that are relevant to the content of this article.
\end{credits}

\bibliographystyle{splncs04}
\bibliography{mybibliography}

\end{document}